\documentclass[conference]{IEEEtran}
\usepackage[utf8]{inputenc}
\usepackage[T1]{fontenc}
\usepackage{tgtermes}
\usepackage[numbers,sort&compress]{natbib}
\usepackage{graphicx}
\usepackage{amsmath,amssymb,amsthm}
\usepackage[hidelinks]{hyperref}
\hypersetup{
  pdftitle={Trust Rules as Explicit MPC: Three Thresholds Match Receding-Horizon Control of Drone Search Fleets},
  pdfauthor={Nicholas Cheng},
  pdfkeywords={model predictive control, active sensing, drone search fleets}}

\theoremstyle{plain}
\newtheorem{proposition}{Proposition}

\newcommand{\Prob}{\mathop{\textnormal{Pr}}\nolimits}
\newcommand{\Min}{\mathop{\textnormal{min}}}
\newcommand{\tx}[1]{\textnormal{#1}}
\newcommand{\RPE}[1]{RPE$_{#1}$}
\newcommand{\MPCS}{MPC$_S$}
\newcommand{\cirr}{c_{\tx{irr}}}
\newcommand{\ndec}{n_{\tx{dec}}}
\newcommand{\Neq}[1]{$N{=}#1$}

\begin{document}
\title{Trust Rules as Explicit MPC:\\ Three Thresholds Match Receding-Horizon Control\\ of Drone Search Fleets}
\author{\IEEEauthorblockN{Nicholas Cheng}
\IEEEauthorblockA{Independent Researcher}}
\maketitle

\begin{abstract}
A drone fleet searching a forest for a lost person must keep deciding whom to trust. An alarm may be the person or a jacket-coloured rock, and a silent teammate may have crashed or only be out of radio range. The goal is the fastest find with no forest left unsearched when drones fail. We give each drone three trust rules it checks on its own: slow down for a few seconds over a weak alarm to re-check it before calling a ground team (the slowed burst); take over a silent teammate's unsearched area only when that beats its own route (the value gate); and let exactly one drone claim each such area (the registry). In a field-calibrated forest simulator, a fleet using the burst finds the person 16.4--17.0\,min sooner than the field threshold L1, the detector setting used in practice, on held-out worlds at every tested fleet size; at 65 drones the mean time to find, capped at two hours, falls from 83.6 to 66.6\,min. The rules were found post hoc on development worlds, and no myopic sequential test, learned residual policy or per-condition tuned rule improves on the burst. Read as control, the rules can do the work of an online receding-horizon planner (model predictive control, MPC): errors that cannot be undone are charged as a terminal cost, and with shared resources priced, the best decision on each alarm or silence is a threshold on one local number. A development-cell pilot against a centralised MPC that sees the whole fleet instantly is reported, and a pre-registered held-out comparison against an equally tuned one is designed.
\end{abstract}

\section{Introduction}\label{sec:intro}

When drones search a forest for a lost person, every minute counts. Two doubts slow the fleet: an alarm may be the person or a jacket-coloured rock, and a silent teammate may have crashed or may sit behind a ridge. Trusting wrongly costs minutes: a ground team sent to an empty spot, two drones on one area, or forest left unsearched. The study's goal is to search as fast as possible while leaving no area uncovered when drones fail or run out of battery. Our idea is that three simple trust rules, each a threshold checked on local information, can do the work of an online planner. The strongest result: a drone that slows to re-check a weak alarm (the slowed burst) cuts the time to find (RMST-120, capped at 120\,min) by 16.4--17.0\,min against field practice (the field threshold L1) on held-out worlds at every tested fleet size (at 65 drones, from 83.6 to 66.6\,min). Giving each orphaned area a single owner is worth 7.0\,min at 65 drones (held-out). Both were found post hoc on development worlds. This paper is one stage of an active programme whose three held-out rounds so far passed 28 of 32, 15 of 15 (primary) and 23 of 29 frozen rows; Sec.~\ref{sec:conclusion} ends with its designed next steps.

In control terms, each drone keeps a belief over the subject's location and its teammates' liveness, and a receding-horizon controller plans the next minutes to find the subject soonest. Explicit model predictive control (MPC) precomputes the online controller's decision law offline as a partition of the state space \cite{bemporad2002explicit}; our hypothesis (Sec.~\ref{sec:mpc}) is that the three rules are an approximate explicit law for that controller. Why would a hand-set threshold ever match online optimisation?

Online optimisation need not win, because some errors cannot be undone. Errors that a later tick can repair are absorbed inside the horizon. Errors that nothing repairs, such as a ground team sent to an empty cell or a second drone flying to an area already taken, must be carried past the horizon by the terminal cost (Sec.~\ref{sec:problem}). Once shared resources are priced, each trust decision becomes a binary test whose value is linear in its posterior, so the relaxed problem's optimal policy is a threshold on one local statistic (Proposition~\ref{prop:threshold}). The proposition fixes the form of the commit, gate and registry decisions; the statistic and the threshold must still be chosen.

\begin{figure*}[t]
  \centering
  \includegraphics[width=\textwidth]{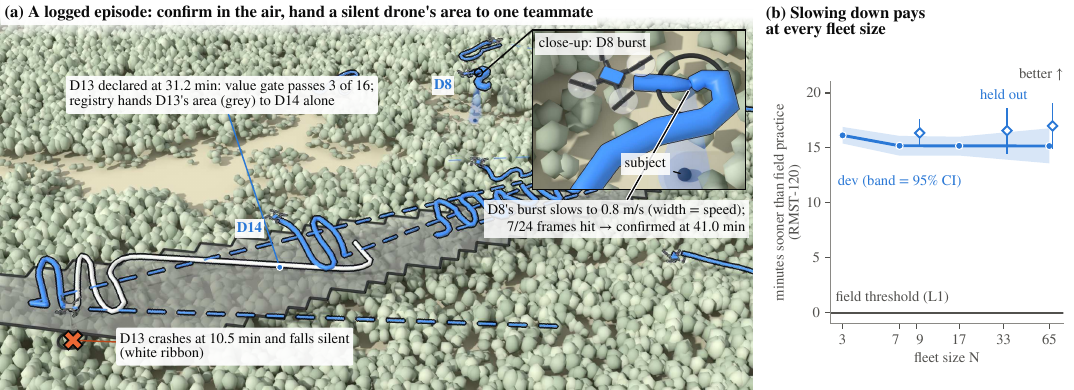}\\
  \includegraphics[width=\textwidth]{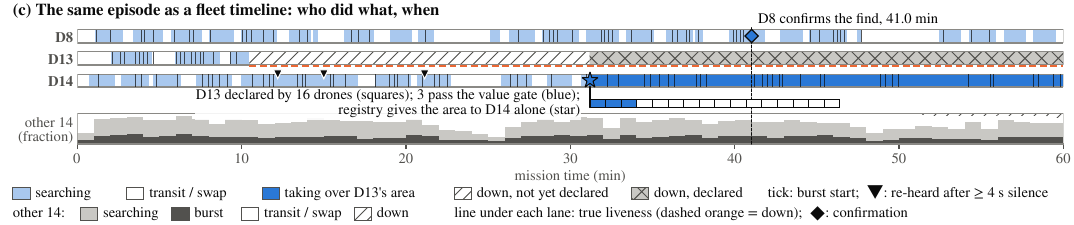}
  \caption{(a)~Both trust decisions in one logged episode, an illustrative render (development seed 710009, \Neq{17}, slowed burst, consistent detector) over a NEON canopy plot; altitude and drone size are not to scale. Blue ribbons trace the last 60\,s of search (dashed = transit; D13: before its crash). D13 crashes at 10.5\,min and falls silent (white ribbon). At 31.2\,min, once its silence passes the battery clock (its predicted battery swap), its 16 teammates declare it; the value gate passes 3 and the registry gives its area (grey) to D14 alone. Close-up: D8 slows to 0.8\,m/s over an alarm (ribbon width = speed); 7 of 24 frames hit and the find is confirmed at 41.0\,min. (b)~Burst gain over the field threshold L1 (time to find, RMST-120) against fleet size: development estimate with 95\,\% CI band; held-out points (diamonds) with 95\,\% CI. (c)~The same episode over time: lanes for D8, D13 and D14 (the other 14 as one band, fraction per mode); ticks: burst starts; triangles: re-heard after a silence of 4\,s or more; squares: declaring drones (blue $=$ passed the value gate); star: registry owner.}
  \label{fig:episode}
\end{figure*}

Three trust rules supply the statistics and thresholds (Sec.~\ref{sec:rules}; one logged episode in Fig.~\ref{fig:episode}). The slowed burst is an active-sensing step: a drone slows over an alarm for 24 extra camera frames and thresholds the hit count before anything irreversible happens. The value gate is a one-step lookahead: a free drone takes a silent teammate's orphaned area only if it beats its own route. The registry is the mutual-exclusion constraint: one owner per orphaned area.

We test in a field-calibrated forest simulator (2 to 256 drones; lossy mesh fitted to 42 field sorties), with predictions frozen before testing, three held-out rounds, and Bayes-optimal and learned comparators on shared worlds and seeds. None of these comparators improves on the burst (Sec.~\ref{sec:results}). A pilot against a centralised scenario MPC that sees every drone's state instantly, under the same false-confirmation constraint, locates where model-based search and the rules part (Sec.~\ref{sec:mpc}).

This paper makes four contributions:
\begin{itemize}
\item Fleet trust as receding-horizon control priced by irreversible minutes; its relaxed optimum is a threshold (Sec.~\ref{sec:problem}).
\item Three local threshold rules that find the person sooner and give each silent teammate's orphaned area one owner; the burst beats L1 at every tested fleet size, confirmed on held-out worlds (Secs.~\ref{sec:rules}, \ref{sec:results}).
\item An irreversibility principle ranking the liveness and coordination mechanisms by the irreversible minutes they protect, accounting for the burst only qualitatively (post hoc) (Sec.~\ref{sec:why}).
\item An approximate-explicit-MPC reading of the rules, with a development-cell MPC pilot and a pre-registered held-out test: an exploratory decision map on synthetic belief states shows where the MPC's own alarm policy takes the rules' burst and where it departs (Sec.~\ref{sec:mpc}).
\end{itemize}

\section{The Trust Problem as a Receding-Horizon Decision}\label{sec:problem}

The fleet has $N$ drones searching a forest for one subject over 120\,min, in ticks of $t_s = 2$\,s ($K = 3600$ ticks). The state at tick $k$ is the subject's cell $\sigma$, the liveness vector $\ell_k \in \{0,1\}^N$ (1 = flying), and each drone's position, battery and coverage record. No drone observes this state. Drone $i$ keeps a belief $b_k^i = \Prob(\sigma,\ell_k \mid \mathcal{I}_k^i)$ over subject location $\times$ teammate liveness. The subject marginal starts from a lost-person prior \cite{koester2008lost} and is updated by every look that fails to detect \cite{koopman1980search,stone1975theory}. The liveness marginal is driven by the silence $s_k^{ij}$, the time since $i$ last heard $j$, and by $j$'s last-heard battery and position.

Each drone acts on mesh-delivered, delayed data: $\mathcal{I}_k^i$ holds $i$'s own observations up to tick $k$, plus each teammate's packet $y_\tau^j$ once the mesh delivers it at $\tau + \delta_\tau^{ij}$, with $\delta_\tau^{ij} = \infty$ for a lost packet. Heartbeats (4\,Hz) and claims are relayed hop by hop over links that switch between good and bad states \cite{gilbert1960capacity}; every image crop sent to the human reviewers pays airtime on each hop. Silence alone thus cannot separate a crash from a lost link.

Only two decisions are controlled; all other motion follows the base plan, which the incident commander re-solves at every battery swap. For each alarm $a$, a detection in cell $q_a$, drone $i$ chooses $u_a \in \{\tx{dismiss}, \tx{review}, \tx{re-look}, \tx{burst}\}$. Review sends a crop to the reviewer pool (6\,crops/min); a re-look hovers over the cell; the burst slows over it (Sec.~\ref{sec:rules}); the last two end in a commit (ground dispatch), a review or a drop. For each silent teammate $j$, drone $i$ chooses $u_j \in \{\tx{wait}, \tx{declare}(r)\}$, where declaring hands $j$'s unflown route, the \emph{orphan}, to one responder $r$. Let $\omega_k^{rj} = 1$ if $r$ owns $j$'s orphan at tick $k$.

Let $T$ be the confirmed-find time. The objective, the time to find (RMST-120, a restricted mean survival time), is $\mathbb{E}[\Min(T,120)] = \sum_{k<K} t_s \Prob(T > k t_s)$, so each tick without a find costs $t_s$. We take as reference the centralised problem: one planner holds the pooled information $\mathcal{I}_k = \bigcup_i \mathcal{I}_k^i$ and chooses all drones' actions $u_m$ from the pooled belief $b_m$, a stochastic MPC over belief states with feedback policies (a finite-horizon partially observable MDP). At every tick it solves, over feedback policies $\mu$ and a horizon of $H$ ticks with terminal cost $V_{k+H}$,
\begin{equation}
\begin{aligned}
 &\Min_{\mu_{k:k+H-1}}\ \mathbb{E}\Big[\sum_{m=k}^{k+H-1} t_s\, \mathbf{1}\{T > m t_s\} + V_{k+H}(b_{k+H}) \,\Big|\, \mathcal{I}_k\Big]\\
 &\tx{s.t.}\ \ u_m = \mu_m(b_m),\ \ b_{m+1} = \Phi(b_m, u_m, y_{m+1}),\\
 &\phantom{\tx{s.t.}\ \ } \textstyle\sum_r \omega_m^{rj} \le 1 \quad \forall j,\\
 &\phantom{\tx{s.t.}\ \ } \Prob(X_a{=}0 \mid \mathcal{I}_m) \le \varepsilon\ \ \tx{for each commit on alarm } a \tx{ at } m;
\end{aligned}
\label{eq:mpc}
\end{equation}
$m$ ranges over $k, \ldots, k+H-1$; the first actions are applied, and \eqref{eq:mpc} is re-solved at $k{+}1$. The last line bounds the chance of a \emph{false confirmation}, a ground team dispatched to a false alarm, on each commit (a chance constraint per decision, not over the trajectory). $\Phi$ is the Bayes filter (the information-state dynamics), which predicts through the subject and liveness dynamics and corrects with the next observation $y$ (looks, delivered packets or silence), $b'(x') \propto p(y \mid x', u) \sum_x p(x' \mid x, u)\, b(x)$. Because $\mu$ is closed-loop, \eqref{eq:mpc} values an action for what it reveals. In the local approximation, drone $i$ replaces $b_k$ by its own $b_k^i$ and chooses only its own actions, with teammates fixed at their last-heard intents. The coupling constraint, which cannot be enforced locally under delay, is left to the registry (Sec.~\ref{sec:rules}). The rules approximate this local problem; the MPC of Sec.~\ref{sec:mpc} solves \eqref{eq:mpc}. For the rules, $H$ is one route leg.

Irreversibility sets the terminal cost: an irreversible error is made inside the horizon, but most of the delay it causes falls beyond it, where only $V_{k+H}$ can charge it. Assume (A1) open trust decisions $e$ interact only through the shared resources $\eta$ priced in Proposition~\ref{prop:threshold}, and (A2) beyond the horizon the fleet follows the base plan, whose cost is $V^0$. Then $V_{k+H}(b_{k+H}) \approx V_{k+H}^0 + \sum_e Q_e(u_e)$. Decision $e$ tests a binary hypothesis $X_e \in \{0,1\}$ ($X_e{=}1$: the subject is in cell $q_a$; teammate $j$ is down) with posterior $\pi_e = \Prob(X_e{=}1 \mid \mathcal{I}_{k+H})$, and
\begin{equation}
 Q_e(u) = \pi_e\, C_e(u,1) + (1-\pi_e)\, C_e(u,0),
 \label{eq:costtogo}
\end{equation}
where $C_e(u,h)$ is the find delay that $u$ causes beyond the horizon when $X_e = h$. $C_e$ is zero for a correct decision. The action's own time $c(u)$ (10\,s for a burst, the hover for a re-look) falls inside the horizon and is paid in the stage cost. A wrong commit dispatches a ground team to an empty cell and cannot be recalled. A duplicate take-over spends a second responder's transit and search, which no later tick returns. A dropped true alarm is undone only on the next pass over the cell, so $C_e(\tx{dismiss},1)$ is the revisit delay. A false declaration costs the responder's travel until it stands down on re-hearing $j$.

\begin{proposition}[threshold under a shared budget]\label{prop:threshold}
Let acting on $e$ use shared resources $\eta_e \ge 0$ (responder minutes, reviewer slots, airtime) priced by multipliers $\kappa \ge 0$, save $G_e > \kappa^\top \eta_e$ minutes if $X_e{=}1$, relative to not acting (for an alarm, the revisit delay $C_e(\textit{dismiss},1)$ of \eqref{eq:costtogo}), and cost $C_e^0 = C_e(\textit{act},0)$ irreversible minutes if not. Let the local statistic $z_e$ have prior odds $o_e$ and a likelihood ratio $\Lambda_e(z)$ monotone in $z$. The Bayes policy of the relaxed problem acts on $e$ iff $\Lambda_e(z_e) \ge (\kappa^\top\eta_e + C_e^0)/\big(o_e(G_e{-}\kappa^\top\eta_e)\big)$, a threshold on $z_e$. One threshold serves a whole event type only if $o_e$, $G_e$, $C_e^0$ and $\eta_e$ are equal across it; otherwise it is set per event.
\end{proposition}

\noindent Relaxing the budget with $\kappa$ separates the problem by event. By Everett's theorem the Lagrangian policy is optimal for the resources it uses \cite{everett1963lagrange}; with discrete decisions a duality gap may remain at the actual budget. Each event's expected gain, $\pi_e G_e - (1-\pi_e) C_e^0 - \kappa^\top \eta_e$, is linear in $\pi_e$, so the Bayes rule acts iff the posterior odds exceed the cost ratio, and under a monotone likelihood ratio this is a threshold on $z_e$ \cite{karlin1956theory}. Ordered three-way routing gives two thresholds by the same argument (Sec.~\ref{sec:rules}). Proposition~\ref{prop:threshold} does not cover the decision to probe (the burst): probing is dual control, whose value should grow with the horizon; the horizon ladder of the pre-registered comparison tests this (Sec.~\ref{sec:conclusion}).

\section{Setting and Field Anchors}\label{sec:setting}

$N$ drones search a forest for a lost person over a 120\,min horizon from 1--3 staging bases on a road. The prior follows lost-person statistics and concentrates mass near trails, roads and drainages \cite{koester2008lost}. Battery packs are swapped at base every 25\,min, and drones crash at $\lambda = 0.02$, 0.1 or 0.3 per flight-hour. Fleet sizes run from 2 to 256. The base plan follows field practice: a hasty search doubles passes on the \emph{hasty band} of trails and drainages.

\begin{figure}[t]
  \centering
  \includegraphics{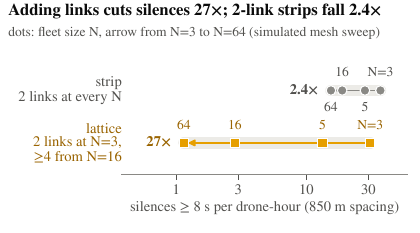}
  \caption{Links per drone set the false-silence rate. Simulated silences of 8\,s or more per drone-hour at 850\,m spacing. Lattices gain links as $N$ grows (2 at \Neq{3}, $\ge$4 from \Neq{16}) and their rate falls steeply; strips keep 2 links per drone at every $N$ and fall far less (title factors: fall in the rate from \Neq{3} to 64).}
  \label{fig:links}
\end{figure}

Two field findings anchor the simulator: links fail independently, and the per-frame hit rate is about half the previously assumed value. Links were logged on 42 sorties (14.0 drone-hours). The rate at which all of a drone's links fall silent together matches the product of its per-link gap processes, with observed/predicted ratio 1.03\,[0.93,\,1.16]. Adding a second link cuts such gaps from 168 to 48 per drone-hour, against 167$\rightarrow$45 predicted, so false silences fall with mesh degree (Fig.~\ref{fig:links}). The detector's receiver operating characteristic (ROC) comes from 80 below-canopy camera passes of 60\,s each. At the field threshold the per-frame hit rate is 0.165\,[0.118,\,0.201], not the former constant 0.30, and frames are nearly independent (lag-1 correlation 0.04). Both laws replace assumed values in every run.

The simulator is batched JAX. Layouts are \emph{area} (radial sectors), \emph{strip} (two links per drone) and \emph{lattice} (four or more links). Links replay a Gilbert--Elliott table \cite{gilbert1960capacity,elliott1963estimates} fitted to the field links, and forests are canopy plots from the National Ecological Observatory Network (NEON). Each drone carries one \emph{consistent} detector: hasty-band and route looks alarm at the same threshold and share verification. Alarm levels L1 to L5 run from strict to permissive. L1, the \emph{field threshold L1} (field practice), is the detector's field operating point and L5 the highest alarm rate the field ROC validates. Alarms that L2--L5 raise but L1 does not form the \emph{weak band}. Detection results use the time to find, actual-find RMST-120 (the sampled confirmed find); liveness and coordination results (Secs.~\ref{sec:distrust}, \ref{sec:why}) use its exact Rao--Blackwellised form, RB-RMST, which credits each pass with its probability of confirming. We report both as gains in minutes (positive $=$ found sooner); a comparator's \emph{gap} is its gain over the burst (negative $=$ it finds later). Gains are paired on shared worlds with world-clustered bootstrap 95\,\% confidence intervals (CIs); the minimum meaningful effect is 1.5\,min.

\begin{figure}[t]
  \centering
  \includegraphics[width=\columnwidth]{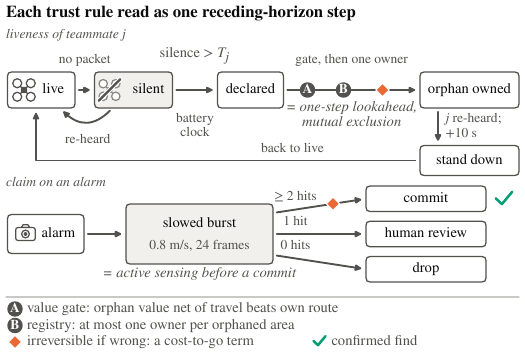}
  \caption{The three trust rules as one state diagram. Top: liveness of teammate $j$. A silence past the battery clock $T_j$ leads to a declaration; on the take-over edge the value gate (badge A) and the registry (badge B) leave one owner. When $j$ is heard again, its responder stands down 10\,s later. Bottom: an alarm triggers the slowed burst; the hit count routes it to commit, human review or drop. Orange diamonds mark edges that are irreversible if wrong, the terms $C_e$ of the cost-to-go \eqref{eq:costtogo}; drop and stand-down are reversible.}
  \label{fig:rules}
\end{figure}

Rules are designed and tuned on development worlds and tested on held-out worlds whose seeds stayed hidden during development. Each held-out row is scored once against a target frozen beforehand: it passes when its CI excludes zero, its lower bound reaches half the development effect, and Holm's correction holds. Round one used unseen forests (28 of 32 rows passed). Round two used fresh seeds and shifted conditions (15 of 15 primary rows passed). Both ran an earlier detector model, in which hasty-band looks detected at the field rate without false alarms, and were scored on RB-RMST, not on actual finds. Round three used the consistent detector: 23 of 29 rows passed, none failed, 4 were underpowered and 2 did not run.

\section{Three Rules and Their MPC Reading}\label{sec:rules}

All three rules end in thresholds, the optimal form for the relaxed problem of Proposition~\ref{prop:threshold} (Fig.~\ref{fig:rules}); the burst's decision to probe at all lies outside the proposition and is tested empirically (Sec.~\ref{sec:results}). Sec.~\ref{sec:mpc} compares the rules with a scenario MPC of \eqref{eq:mpc} and maps where their decisions differ.

When its detector alarms, a drone slows from its 4\,m/s search speed to 0.8\,m/s over the 10\,m alarm cell, so that its 2\,Hz camera keeps the cell in view for 24 more frames. Two or more hits commit, one hit goes to human review, and none drops the alarm. These constants follow from the camera geometry; a later per-condition grid (Sec.~\ref{sec:results}) re-selected them. Field frames are nearly independent (correlation 0.04), so the hit count is a binomial draw whose likelihood ratio rises with the count, and the three routes are thresholds on it (Proposition~\ref{prop:threshold}). For a weak alarm, both final choices in \eqref{eq:costtogo} are costly (Sec.~\ref{sec:problem}). The burst pays 10\,s to push $\pi_e$ towards 0 or 1 before choosing; a hover re-look buys the same evidence with minutes of lost search. Because the check is cheap, the burst can afford the weak band's far higher alarm rate, not just the alarms at L1.

The value gate decides who takes over a silent teammate $j$; the battery clock (part of this rule, not a fourth) decides when. From $j$'s last-heard battery and position, each drone predicts when $j$ must reach base for its pack swap, $T_j$, and declares $j$ once the silence outlasts $T_j$ plus a margin and nobody has heard $j$ since. A drone that loses its links still returns to swap and is heard at base, so the liveness posterior jumps at a missed predicted swap, and the clock's threshold sits there. The gate is then a one-step lookahead with travel charged: a free drone $r$ takes the orphan only if the orphan's residual detection probability per minute, counting $r$'s travel to it, exceeds that of $r$'s own remaining route. It keeps the better next leg of two plans: a one-leg lookahead of \eqref{eq:mpc} with the base-plan terminal cost $V^0$ of (A2), exact only for legs of equal length. Travel is the irreversible part of a take-over, so the gate charges exactly the minutes a false declaration would waste.

The registry enforces the coupling constraint $\sum_r \omega^{rj} \le 1$ of \eqref{eq:mpc} with a token rather than a joint solve, as in sequential (priority-ordered) distributed MPC \cite{richards2007robust}, where an earlier agent's plan is a fixed constraint for later ones. The first claim broadcast over the mesh wins, with a same-tick tie-break, and later claimants keep their own routes.

\section{Results: No Tested Comparator Beats the Slowed Burst}\label{sec:results}

\begin{figure}[t]
  \centering
  \includegraphics[width=\columnwidth]{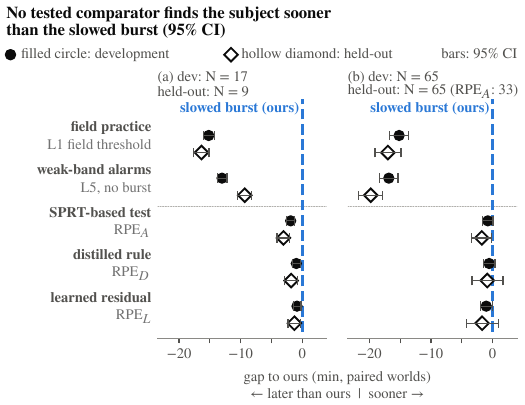}
  \caption{The comparator ladder. Each row is the gap to the slowed burst in actual-find RMST-120 (min, 95\,\% world-clustered CI) on paired worlds; left of the dashed blue line (ours) the comparator finds the subject later. RPE: reversibility-priced escalation arms (Sec.~\ref{sec:ladder}). Filled circles: development; hollow diamonds: held-out round three (fleet sizes in each panel header). The dotted line separates the two development runs (L1, L5 above; RPE arms below, other seeds).}
  \label{fig:ladder}
\end{figure}

From L1 to a learned policy, no tested comparator beats the slowed burst (Fig.~\ref{fig:ladder}).

\subsection{The ladder}\label{sec:ladder}

The field threshold L1 verifies each alarm by a hover re-look or the reviewer pool. L5 verifies weak-band alarms the same way and is the level that tuning over all five picks in most conditions (12,320 rollouts per condition). \RPE{A} (reversibility-priced escalation, analytic) is a sequential test on the same alarms, derived from Wald's sequential probability ratio test \cite{wald1948optimum} and Bayes-optimal under independent frames and linear shadow prices. It truncates at posterior boundaries, splits alarms three ways (reject, delegate to review, commit), admits responders locally, and prices each choice in closed form from residual mass, revisit time and review latency. Its constants are set, not searched; one value term was revised once on development seeds. \RPE{L} is a learned residual \cite{johannink2019residual,silver2018residual}: a 1,220-parameter attention network that corrects those prices from local features and the intents heard from teammates. It is trained by evolution strategies \cite{salimans2017evolution} under domain randomisation (24 policies $\times$ 24 worlds per generation, 60 generations at \Neq{17} then more at \Neq{65}, best of four seeds on a check block). \RPE{D} is its five-feature distillation. A per-condition grid over burst length (12--24 frames), alarm level (L3--L5) and confirm count (2--3 hits), tuned on 512 development worlds per condition, tests context-dependent tuning of our own rule. All of these act only on what a drone observes or hears, plus the shared reviewer pool. L1 and L5 come from one development run (1000--4500 worlds per condition), the RPE arms from a separate run on other seeds (6544 worlds at \Neq{17}).

The burst beats L1 at each tested fleet size from 3 to 65 and at both re-look costs where both were run ($N = 7$, 17), and raises the chance of a find within 120\,min by 11--14 points. It also commits fewer false confirmations: at most 0.07 per episode, against 0.06--1.05 for L1 and 2.9--7.3 for L5. On held-out round three the gain is 16.4, 16.6 and 17.0\,min at $N = 9$, 33 and 65, 12.2 on a strip with harsh links and 8.0 on RMST-60, the same metric truncated at 60\,min. Under the earlier detector model it replicates at 11.6--14.5\,min (development).

L5 helps only small fleets: 13.3\,min over L1 at \Neq{3}, $-$1.7 at \Neq{65}. Large fleets cannot afford hover re-looks, so the burst's gain over L5 grows from 2.8 to 16.8\,min; on held-out worlds it grows by 9.5\,[6.9,\,12.2] from \Neq{9} to 65.

The sequential test \RPE{A}, Bayes-optimal only under its own pricing, finds the subject later than the burst because its early stops drop true confirmations and add false confirmations. Its gap is $-$3.04\,[$-$4.10,\,$-$2.01]\,min on held-out worlds at \Neq{9}, and it is significantly ahead of the burst in no development or held-out condition. The learned residual recovers 125--141\,\% of a planted handicap, and its distillation \RPE{D} keeps 94--100\,\% of its gain. Yet both end behind the burst: the gap is $-$1.01\,[$-$1.94,\,$-$0.05]\,min for \RPE{L} at \Neq{65} and $-$0.95\,[$-$1.59,\,$-$0.31] for \RPE{D} at \Neq{17}. Neither gains on held-out worlds ($-$1.7 and $-$1.0\,min).

Context-dependent policies have little headroom left. The per-condition grid chose the burst's configuration in 19 of 19 conditions. In earlier development runs, choosing the best existing rule per condition changes the time to find by $-$0.24\,[$-$1.17,\,0.19]\,min, and a world-level oracle gains 0.12--0.14\,min (upper bound 0.34) at \Neq{65}.

\subsection{Distrust fast, own once}\label{sec:distrust}

Because the value gate makes a false take-over nearly free, a silent teammate can be declared down quickly. With the gate on, timeouts of 4 to 16\,s lose 0.44--0.80\,min in total to a liveness oracle that declares a drone down exactly when it crashes, 0.009--0.023\,min per false take-over (held-out: 0.010 and 0.011). Switching the gate off with the detector unchanged costs 10.3--50\,min, and 26.8 on a held-out strip at \Neq{17}. The gate's value rises with spacing, from 9.5 to 38.3\,min between 700 and 2500\,m on an exploratory development grid, and by 34.8\,[32.8,\,36.8] from 700 to 2300\,m on held-out worlds. With errors this cheap, timing matters little: the battery clock loses at most 0.52\,min to the oracle at $N = 2$--256 (frozen prediction, passed) and at most 0.45 on held-out worlds.

Duplicate ownership, not slow distrust, is what costs minutes. Removing the registry, so that every drone that declares a silence may claim the orphan, loses 7.00\,min at \Neq{64} (development), 7.00\,[6.84,\,7.16] at \Neq{65} (held-out) and 0.57--7.31\,min across the four conditions of a separate development factorial. Gate and registry substitute for each other: each is worth 1.01--2.08\,min more without the other, since both block responses that re-hearing the teammate cannot undo.

\section{Why: Irreversibility Prices Liveness and Coordination}\label{sec:why}

One principle separates the liveness and coordination mechanisms that won from those that did not: a mechanism is worth the decisions it changes times the irreversible minutes each wrong decision costs,
\begin{equation}
 \delta J \approx \ndec\, \cirr - c_{\tx{mech}}.
 \label{eq:principle}
\end{equation}
Here $\delta J$ is the mechanism's RB-RMST gain, $\ndec$ the number of decisions per episode it changes, $\cirr$ the irreversible minutes per wrong decision, and $c_{\tx{mech}}$ its own running cost. In the terms of Sec.~\ref{sec:problem}, $\cirr$ is the term $C_e$ of the cost-to-go \eqref{eq:costtogo}. The principle is post hoc: we formed it after a \emph{frozen cost model} (a shared-budget pricing of each cost, fixed before the development tests) passed 7 of its 32 predictions, and then tested it forward.

\begin{figure}[t]
  \centering
  \includegraphics[width=\columnwidth]{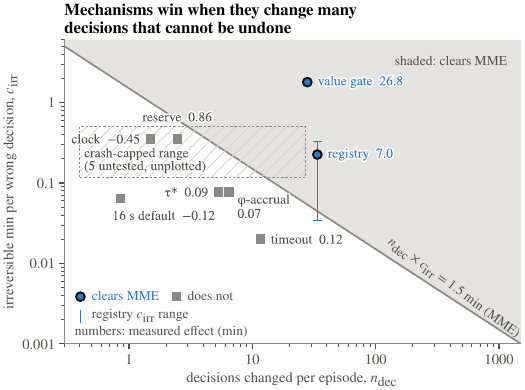}
  \caption{Liveness and coordination mechanisms win only when they change many decisions that cannot be undone. Horizontal: decisions changed per episode, $\ndec$; vertical: irreversible minutes per wrong decision, $\cirr$; labels give the measured effect (min). Shaded: product above the 1.5\,min minimum meaningful effect (MME). Blue circles: clears the MME; grey squares: does not. Labels: clock, the battery clock; reserve, a 16\,s timeout with one reserve drone at base; $\tau^*$, a trust horizon; $\phi$-accrual, an accrual failure detector; timeout, a 4\,s against a 16\,s timeout; 16\,s default, the literature's default timeout. Hatched box: range of the crash-capped family (crashes per episode $\times$ per-crash ceiling); clock and reserve are its two tested members, the other five are untested and not plotted. Detection mechanisms are excluded because their irreversible cost cannot be priced a priori in fleet minutes. The registry's $\cirr$ range over its source conditions (bar, 0.03--0.33) reaches below the MME line at its low end, and the gate is over-predicted (50.0 predicted against 26.8\,min measured).}
  \label{fig:principle}
\end{figure}

Fig.~\ref{fig:principle} places each liveness and coordination mechanism by these two factors. Each $\cirr$ comes from a different condition or arm than the mechanism's own effect, so the product predicts the effect rather than restating it. Only the value gate and the registry clear the 1.5\,min minimum meaningful effect, and both remove responses that no later re-hearing reverses. A duplicate take-over costs 0.21\,min, while a gated false take-over, which stand-down undoes, costs 0.009--0.023\,min. Timeout tuning, $\phi$-accrual and trust horizons refine decisions the gate has already made cheap, so they tie. Mechanisms that act on crashes see too few decisions: a crash re-coverage ceiling of 3.8\,min caps the whole family.

The principle located each cost that the frozen cost model mispriced. It charged a false take-over the full fly-in and duplicated search, about 7\,min, as if it were irreversible; stand-down and the gate make it nearly free. It priced duplication at most 0.4\,min; the registry is worth far more (Sec.~\ref{sec:results}).

The frozen cost model also treated a re-look as a free, reliable check, but in the simulator it is a hover whose search time is lost; this mispricing accounts qualitatively for the burst, a detection mechanism outside Fig.~\ref{fig:principle}. A weak-band alarm is the fleet's most frequent decision: at \Neq{64}, weak-band alarms without the burst trigger 3062 hover re-looks per episode. Checking it by hovering spends search minutes that no later pass returns. The burst replaces that irreversible hover with a 10\,s slow-down on the drone's own route, so the fleet checks the same alarms at almost no irreversible cost.

Forward tests on development worlds, with predictions written before the runs, agreed. Pricing the hover as the binding cost predicted that a short slow-down would beat it; the burst's gain over the hover matched the pre-run arithmetic in direction in 5 of 5 conditions. Pricing a wrong take-over by silence duration rather than count predicted the per-decision cost law, and the duration model fit better (0.92 against 0.80). Where long silences made each wrong take-over dearer, isolated drones declared fewer teammates, so the product stayed small.

\section{The Rules as Approximate Explicit MPC}\label{sec:mpc}

\begin{figure}[t]
  \centering
  \includegraphics[width=\columnwidth]{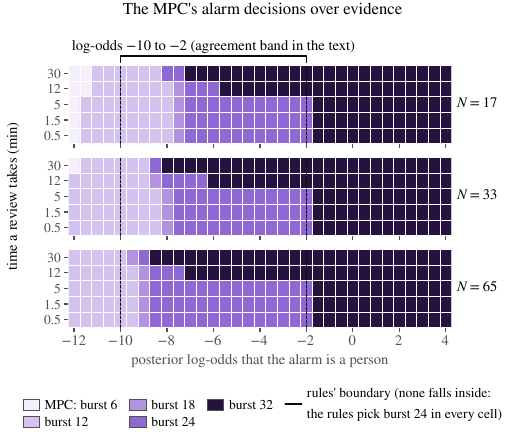}
  \caption{Approximate explicit MPC: the tuned \MPCS's chosen action for an alarm, over the posterior log-odds that the alarm is a person (x) and the time a review takes (y), one panel per fleet size $N$. Each cell shows the majority action over three belief realisations (the median burst where all three differ); review and hover are never chosen. The rules pick the 24-frame burst in every cell, so no rule boundary falls inside the grid. The bracket marks the MPC's 24-frame burst region. Exploratory, on synthetic belief states, not logged decisions.}
  \label{fig:map}
\end{figure}

We compare the rules with a centralised scenario MPC (\MPCS) that solves \eqref{eq:mpc} online at the base. It sees every drone's state and alarms instantly, without the mesh. Its actions are the rules' actions (the four alarm actions, the slowed burst included, and wait or declare; other motion follows the base plan), each rolled out over sampled subject and liveness futures. Its terminal cost is $w_T$ times the unfound belief mass times the time left, with $w_T$ tuned; it deliberately does not use the rules' $C_e$ of \eqref{eq:costtogo}, so a tie is not built in. It commits only under the per-decision false-confirmation constraint of \eqref{eq:mpc}, with $\varepsilon$ capped at the rules' false-confirmation rate. The burst's constants come from the camera geometry. The pilot below runs \MPCS{} at untuned default settings; the decision map uses settings tuned on development worlds by a two-stage search with at least the rules' selection budget.

The pilot runs on the development cell at \Neq{17} (271 still and 129 walking subjects; CIs $\pm1.96$\,SE, not clustered by world). \MPCS{} uses a motion-aware model: a prior share of walking subjects, who move by a trail-following walker model whose trail attraction the simulated walkers share. Its pre-registered motion gate required the MPC to come close to the rules on walking subjects while keeping most of its advantage on still ones. The gate failed: the \MPCS$-$rules gap in gain over L1 (negative $=$ rules better) is 5.13\,min on still subjects (CI 1.2 to 9.1) and $-$13.05\,min on walking ones (CI $-$22.5 to $-$3.6). In an exploratory diagnostic (no CI), forcing the rules' long confirmation burst narrows the walking gap to 1.27\,min (the MPC still slower), suggesting the shortfall lies in how the MPC values long bursts under its motion-aware model, a choice the rules make explicitly. As robustness context (exploratory), on walkers that do not follow trails, so that the trail-following walker model is wrong, the walking gap is $-$5.47\,min (CI $-$14.1 to 3.1). The shared false-confirmation constraint holds: the MPC arms confirm falsely 0.005--0.013 times per episode against the rules' 0.015. In an exploratory sweep on synthetic belief states, not logged decisions (Fig.~\ref{fig:map}), the tuned \MPCS's own alarm policy is a threshold partition in posterior log-odds. For log-odds $-10$ to $-2$, its 24-frame burst region, it chooses the rules' slowed burst in a fraction 0.67 of states (0.82 value-weighted), and the rules' liveness wait costs at most 0.14\,min under the MPC's model. Pooled agreement is 0.29 raw and 0.044 value-weighted (alarms 0.295 and 0.008); the MPC diverges at strong evidence, where it prefers a 32-frame burst. A rule decision is a few comparisons, while an MPC decision rolls out every action over sampled futures: counted per decision (descriptive), the rules take 64 arithmetic operations per teammate decision and 7 per alarm on 41 bytes of state, against $6.3\times10^5$ and $2.0\times10^5$ on 138071 bytes for \MPCS{} at \Neq{65}.

\section{Related Work}\label{sec:related}

Explicit MPC computes its law offline by multiparametric programming \cite{bemporad2002explicit,alessio2009survey}; our rules would be an approximate explicit law for a discrete problem over beliefs, reached by tuning a closed form rather than by partitioning a state space. Dual control and active sensing spend control effort to gain information before committing \cite{feldbaum1961dual,mesbah2018stochastic}; the burst is such a probing step, priced by what a wrong commit cannot undo. Distributed MPC coordinates agents through coupling constraints \cite{richards2007robust,scattolini2009architectures}; the registry is one. Scenario MPC replaces the uncertainty with sampled futures \cite{calafiore2013robust,schildbach2014scenario}; Sec.~\ref{sec:mpc} uses it as the comparator.

Timeout failure detectors trade detection time against mistakes \cite{chandra1996unreliable,chen2002quality}; $\phi$-accrual, adaptive timeouts and SWIM/Lifeguard reduce false suspicion \cite{hayashibara2004phi,bertier2002implementation,das2002swim,dadgar2017lifeguard,friedman2009evaluating,greve2012eventually}. Degree-controlled connectivity \cite{penrose1999connectivity,bettstetter2002minimum} gives the mathematics of our mesh-degree law, which we test in the field.

Multi-robot teams handle silent teammates with overdue rules borrowed from aviation alerting \cite{icao2018annex11}, leases, single ownership and re-auction \cite{gerkey2002sold,fua2005cobos,choi2009consensus}, replanning on missed rendezvous \cite{bramblett2023epistemic,bramblett2024robust} and pre-assigned backups \cite{tambe1997towards,shriyam2020incorporation}; we find that the reaction rule, not the detector, sets the cost.

The closest precedent for our alarm threshold prices an automatic-target-recognition threshold against a search budget \cite{kish2007optimal,jacques2002modeling}; queueing models bound human review \cite{savla2012dynamical,cummings2008predicting}, and drone search work keeps a human in the loop to review detections \cite{barr2025advising,goodrich2008supporting}. The burst is a fixed-sample cousin of the sequential probability ratio test \cite{wald1948optimum}, and the principle echoes the option value of waiting before an irreversible commitment \cite{dixit1994investment}.

\section{Conclusion and Limitations}\label{sec:conclusion}

A drone search fleet should slow down to confirm an alarm, distrust a silent teammate fast, and let one drone own each orphaned area. One post-hoc principle ranks the liveness and coordination mechanisms and accounts for the burst only qualitatively: a mechanism is worth the decisions it changes times the irreversible minutes each wrong one costs. Read as control, each rule is a threshold that the relaxed receding-horizon problem prescribes, and a held-out comparison with a tuned MPC is pre-registered. Whether context-aware policies pay in forests where irreversible costs vary remains open.

\paragraph*{Limitations} System-level effects are simulated; the field anchors come from one site and one camera, and the ROC holds up to 2.6 alarms/min. The burst's gain is measured against the simulator's hover re-look and review costs, which no field data calibrate. Field frame independence was measured 1--2\,m apart; burst frames are 0.4\,m apart. Links were logged to 700\,m, so larger spacings extrapolate the fitted table. At a frame correlation of 0.5 the burst's gain over weak-band alarms vanishes at $N = 7$, while it still beats L1 by 6.9\,min; correlated clutter removes its false-confirmation advantage over L1. Weak-band alarms without the burst gain only as much as the reviewer model allows. Reacting to silence is worth little at realistic crash rates, the registry is worth almost nothing in strip layouts, and with a base 2\,km away the battery clock sits 1.3--1.5\,min from its oracle. The metric does not charge a ground dispatch per false confirmation. The MPC's terminal weight is tuned on time to find, so it can partly absorb irreversible costs that its terminal cost does not model. The MPC's pre-registered motion gate failed on the development cell (Sec.~\ref{sec:mpc}): under its motion-aware model it trails the rules on walking subjects.

The burst, the value gate and the registry were found after the frozen predictions, and the per-condition grid that chose the burst has it at its edge on every axis, so that choice holds within the grid. Under the earlier detector of rounds one and two the burst gains 11.4\,min at \Neq{7} (the \Neq{17} row, 9.4, was underpowered); round three reused earlier held-out forests with fresh seeds. Re-scored on actual finds, weak-band rows of rounds one and two reverse at large $N$, and the gate's second held-out strip row (7.4\,min at 1300\,m) missed its frozen target. With a distant base the burst's held-out gain fell to 6.2\,min (underpowered). Two further round-one rows failed: the timeout loss on a strip (0.1\,min) and a learned-threshold row (0.4\,min). Threshold tuning used the earlier detector and RB-RMST. Held-out actual-find intervals are about $\pm$4\,min.

\paragraph*{Ongoing work} These steps are designed and run in this order; later versions add their results. (1)~A pre-registered held-out comparison (M1) at \Neq{33} and 65 tests whether the rules, using only local information, match an equally tuned, motion-aware centralised MPC, beside a mesh-informed MPC and a full-information reference, each MPC tuned with at least the rules' selection budget. The rules match if their difference in time to find is shown to lie inside a narrow margin fixed in advance and they keep nearly all of the MPC's gain over L1; it is not yet scored. A negative result would mean that the rules leave gain a fleet-wide planner can capture, and the next version would target where the two part. (2)~Its two pre-registered extensions add a horizon ladder, re-tuning the MPC at each horizon, and a third held-out condition with lossier links. (3)~A below-canopy flight trial of the burst on weak-band alarms measures, under real occlusion, the frame correlation behind the burst. (4)~Finally, the rules join a planner that also chooses paths and speed and takes calculated risks, aiming at the shortest time to find.

\bibliographystyle{IEEEtranN}
\bibliography{references}
\end{document}